%% file: main.tex
\documentclass{article}

\usepackage[preprint]{corl_2026} 

\usepackage{amsmath}
\usepackage{amssymb}
\usepackage{algorithm}
\usepackage{algpseudocode}
\usepackage{booktabs}
\usepackage{graphicx}
\usepackage{multirow}
\usepackage{array}
\usepackage{enumitem}
\usepackage{makecell}

\DeclareMathOperator*{\E}{\mathbb{E}}
\title{
Agent-Guided Reinforcement Learning\\ for Robot Policy Improvement
}

\author{
  \textbf{Weijun Dong$^{1,\ddagger}$ \quad Carl Qi$^{2,3}$ \quad Mingyuan Zhang$^4$ \quad Manikantan Nambi$^3$}\\
  \textbf{Lillian J. Ratliff$^{3,5}$ \quad Jeroen Vanbaar$^{3,\dagger}$ \quad Dylan Randle$^{3,\dagger}$ \quad Jose Barreiros$^{3,\dagger}$}\\[0.6em]
  {\normalfont\small $^1$ UC San Diego \enspace $^2$ UT Austin \enspace $^3$ Amazon \enspace $^4$ Northeastern University \enspace $^5$ University of Washington}
}

\begin{document}
\maketitle
\begingroup
  \renewcommand{\thefootnote}{\fnsymbol{footnote}}
  \footnotetext[2]{Equal advising.\quad $\ddagger$ Weijun Dong, Carl Qi, and Mingyuan Zhang were interns at Amazon during this work.}
\endgroup


\begin{abstract}
Reinforcement learning (RL) over generalist robot policies is a promising path to advance robotic manipulation, but it is bottlenecked by low sample efficiency: the RL learner must discover how to correct its own suboptimal behaviors through costly uninformed exploration. Meanwhile, modern foundation models can provide rich priors over both successful behaviors and counterfactual actions, supplying exactly the knowledge that the RL algorithm itself lacks. We introduce a novel framework that turns this prior into action-level guidance for reinforcement learning. When a rollout fails, a tool-using reasoning agent analyzes the trajectory, identifies states where actions can be improved, and produces action proposals for them. These diagnoses run asynchronously alongside training without blocking online rollouts. We incorporate the proposed actions into policy training via a soft imitation objective alongside the RL loss, steering subsequent exploration toward the reasoning agent's suggestions. We evaluate on ten LIBERO manipulation tasks, where our method achieves $6.9\times$ the normalized success throughput of the strongest pure-RL baseline within a 400-episode interaction budget. Moreover, our RL framework outperforms directly imitating the agent's proposals, especially when the agent is weaker.
\end{abstract}

\keywords{Reinforcement Learning, Agentic Robot Learning, Manipulation} 


\input{texts/introduction}
\input{texts/related_work}
\input{texts/method}
\input{texts/experiments}
\input{texts/conclusion}



\clearpage


\bibliography{ref}  

\input{texts/appendix}

\end{document}

%% file: texts/introduction.tex
\section{Introduction}
Generalist robot policies trained on large and diverse robot data have shown strong generalization across a wide range of manipulation tasks and scenes \citep{team2025gemini, intelligence2025pi_, bjorck2025gr00t, intelligence2026pi, ye2026world}. For real-world deployment, however, generalization alone is insufficient. High reliability and high execution efficiency are equally important. Real-world reinforcement learning (RL) on top of a pretrained generalist policy is a promising route toward this goal \citep{guo2025improving, xu2026rl, pi06vla, li2025gr}. Since the policy learns from its own interaction with the environment, training naturally concentrates on the situations where the policy fails and drives it to act correctly in them, offering a high performance ceiling.

However, the RL algorithm operates without any understanding of the physical world. When a rollout fails, it cannot infer what went wrong or what behavior would lead to success, and improvement must come entirely from exploration and reward-driven gradient updates. This makes current methods highly sample-inefficient, a serious bottleneck when real-world interaction is expensive.

On the other hand, a recent line of work has demonstrated that foundation-model agents can control robots directly, solving a range of tasks zero-shot by reasoning about the scene, formulating plans, and issuing actions or orchestrating lower-level skills \citep{shi2025maestro, su2026astra, fu2026cap, galanti2026addressing}. While scaling these approaches to high success rate and execution efficiency remains an open question, these results demonstrate that foundation models carry a strong understanding of the physical world and can translate it into effective action-level decisions. This is exactly the capability that RL lacks. A natural question is: \textit{can this prior be effectively incorporated into the RL process to guide exploration?}

We answer this question by using a tool-using foundation-model agent to guide RL during training. When a rollout fails, the agent analyzes the collected trajectory asynchronously, identifies states where the original actions can be improved, and produces an action proposal at each of them. As the policy evolves and encounters new failure modes, the agent produces proposals for the newly visited states. These proposals enter the policy update through a soft auxiliary imitation loss, biasing the policy toward the agent's suggested behavior and thereby guiding subsequent exploration. When the proposals are imperfect, the RL objective remains free to optimize further. In this way, the foundation model's understanding of the physical world is effectively brought into the RL process as an actionable prior, enabling strong performance within a limited interaction budget. Our contributions are summarized as follows:
\begin{itemize} [leftmargin=2em, itemsep=2pt, topsep=2pt]
  \item We propose a tool-using agentic pipeline in which a foundation-model agent analyzes collected trajectories offline and produces action-level proposals at states where the behavior can be improved.
  \item We introduce an online RL framework in which rollout collection, asynchronous agent analysis, and policy optimization form a continuous loop. The agent's action proposals are incorporated into policy updates through a soft imitation loss, effectively channeling the foundation model's knowledge into RL learning.
  \item We evaluate on ten LIBERO tasks, where our method reaches $6.9\times$ the normalized success throughput of the best pure-RL baseline within a 400-episode budget. Moreover, RL over these proposals outperforms directly imitating them on average, and the gap widens under a weaker guiding model, showing that RL can improve beyond imperfect proposals.
\end{itemize}

\begin{figure}[t]
  \centering
  \vspace{-0.05cm}
  \includegraphics[width=\linewidth]{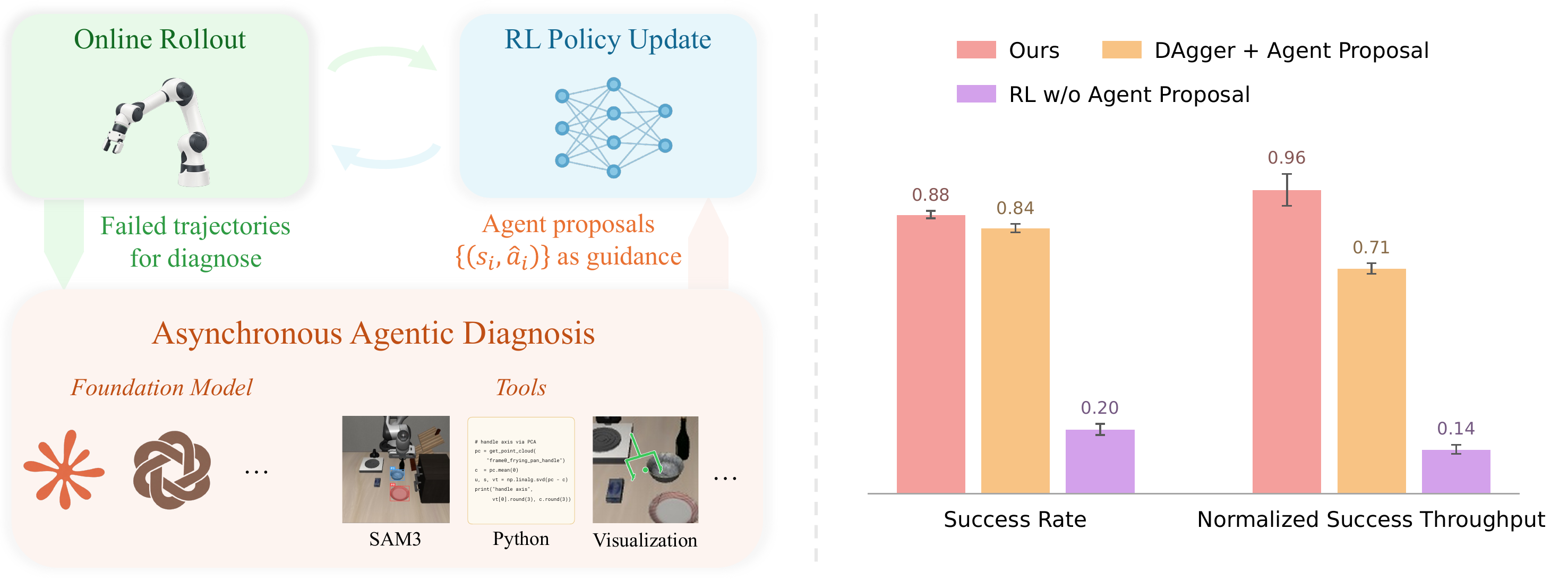}
  \vspace{-0.5cm}
  \caption{\textbf{Overview.} Left: our online reinforcement learning loop, in which a foundation-model agent asynchronously diagnoses failed trajectories and returns action proposals that guide policy updates. Right: on ten LIBERO tasks, the agent's guidance lifts success rate far above RL without it, and RL attains higher execution efficiency than DAgger under the same agent.}
  \vspace{-0.25cm}
  \label{fig:teaser}
\end{figure}

%% file: texts/related_work.tex
\section{Related work}

\paragraph{Foundation-Model Agents for Robotic Manipulation.}
A growing line of work places a foundation-model agent directly in the control loop. Given a task and the current observation, the agent reasons about the scene, generates a plan, and either issues actions itself or orchestrates lower-level modules and skills, closing the loop over the outcomes it observes \citep{fu2026cap, shi2025maestro, galanti2026addressing, su2026astra, hu2026via}. Some of these systems also improve over time by having the agent edit its own artifacts: rewriting behavior code from rollout logs \citep{xiao2026enpire}, growing a reusable skill library \citep{lu2026aspire}, or self-organizing a computation graph that is later executed without the agent \citep{chen2026gap}. Across these efforts, under limited online interaction budgets, obtaining a policy that achieves high success rates with smooth, fast execution remains an open question. Our results in simulation (Section~\ref{sec:results}) suggest a promising step in this direction. Beyond authoring code artifacts, \citet{xiao2026enpire} further use the agent to rewrite RL training code across full iterations, shaping the policy indirectly through algorithm-level edits. In contrast, our method feeds the agent's action proposals directly into the RL objective, allowing the foundation model's behavioral prior to shape the policy more directly and more frequently.

\paragraph{RL Post-training of Robotic Policies.}
Recent work improves pretrained generative robot policies through reinforcement learning, either by directly adapting the policy parameters or by steering a frozen policy. The former includes value-guided and policy-gradient methods for diffusion and flow policies \citep{li2025gr,psenka2024qsm,ren2024dppo,park2025fql,zhang2025reinflow,mcallister2025fmpg,lei2025rl}, as well as approaches that adapt an auxiliary policy online and distill it back into the base model \citep{xiao2025pld}. The latter keeps the pretrained generative policy fixed and searches within its latent or noise space: reranking latent proposals using learned values \citep{nakamoto2024vgps}, training actors directly over the policy's noise variables \citep{wagenmaker2025dsrl}, steering generation through constrained latent perturbations \citep{simsir2026lpds}, or inverting demonstrated actions into noise-space RL training data \citep{tang2026frs}. 

A separate line of work targets the sample efficiency of real-world RL through interventions during rollouts. Human-in-the-loop methods let a human intervene to correct the policy \citep{luo2025precise,lu2026unisteer}, at the cost of continuous human attention throughout training. \citet{deng2026uniintervene} learn a recovery module that returns the robot to a recoverable earlier state, reducing the human intervention required. Closer to us, \citet{chen2026accelerating} replace the human intervener entirely with a tool-using agent that issues corrective waypoints when the policy deviates from expert behavior; each call blocks the rollout, so the agent's inference latency and reasoning depth trade against training throughput. Our method instead runs the agent post-hoc on completed failure episodes, entirely off the rollout loop, allowing many diagnoses to run in parallel and giving the agent ample room for extended reasoning.

%% file: texts/method.tex
\section{Method}

We propose a novel framework that improves a base policy through online RL, guided by a foundation-model reasoning agent. The system runs as a continuous loop: the policy collects rollouts in the environment, a reasoning agent analyzes failed episodes asynchronously in parallel, and policy optimization consumes both environment returns and the agent's proposals.  Section~\ref{sec:diagnosis} introduces the agentic diagnosis pipeline, and Section~\ref{sec:rl} describes how these proposals are integrated into the RL loop.

\subsection{Agentic Diagnosis of Failed Rollouts}
\label{sec:diagnosis}

In this section, we introduce an agentic diagnosis pipeline to turn failed rollouts into corrective guidance for RL. A reasoning agent receives a complete failed trajectory, analyzes it to understand why the task failed, and proposes better actions at states where it believes improvement is possible. The agent operates through multi-turn reasoning with tool use, iteratively inspecting observations, computing quantities of interest, and calling external specialist models before arriving at its proposals. This analysis is conducted post-hoc over the recorded episode without intervening in the environment. The underlying foundation model is interchangeable (e.g., Claude or ChatGPT).

\textbf{Input.}
The agent receives a complete failed trajectory, comprising the natural-language task instruction, multi-camera RGBD streams, the commanded action log, the end-effector pose trajectory, and camera calibration. All of these are stored as read-only files that the agent can access at any point during its reasoning. No privileged simulator state is exposed.

\textbf{Output.}
Through its reasoning, the agent identifies states where it judges the rollout to be deviating from successful task completion and where it can propose a better action. At each such state, the agent outputs a short-term target end-effector pose and gripper state. This proposal is then converted into a proposed action chunk $\hat a$ ready to be consumed by the RL algorithm (see Appendix~\ref{app:pose_to_action}).

\textbf{Tools.}
Beyond standard file access for browsing frames, logs, and task specifications, the agent has access to the capability tools listed in Table~\ref{tab:tools}, which fall into three groups that together form a closed loop: the agent can query external specialist models for perception and grasp generation, perform numerical computation, and verify its hypotheses through visualization, iterating over multiple turns to arrive at its final proposals.

\begin{table}[t]
\centering
\caption{Capability tools available to the diagnosis agent.}
\vspace{-0.1cm}
\label{tab:tools}
\footnotesize
\setlength{\tabcolsep}{4pt}
\begin{tabular}{@{}p{0.13\linewidth}p{0.265\linewidth}>{\scriptsize}p{0.56\linewidth}@{}}
\toprule
\textbf{Group} & \textbf{Tool Name} & \multicolumn{1}{l}{\textbf{Function}} \\
\midrule
\emph{Computation} & \texttt{run\_python} &
Executes arbitrary agent-written Python (with \texttt{numpy}) in an isolated sandbox. \\
\midrule
\multirow{5}{=}{\emph{External model calls}} & \texttt{locate\_object} &
Given a text prompt and a specified image, segments the object using SAM3 \citep{carion2026sam} and returns
a mask overlay image, per-instance confidence scores, and world-frame 3D point clouds. \\
& \texttt{plan\_grasp} &
Given a frame and an object point cloud from \texttt{locate\_object}, generates scored $6$-DOF grasp
candidates in the world frame using Contact-GraspNet \citep{sundermeyer2021contact}. \\
\midrule
\multirow{5}{=}{\emph{Visualization}} & \texttt{overlay\_points} &
Given a frame and a set of world-frame 3D points, overlays the visible ones as numbered markers
on all camera images of that frame. \\
& \texttt{visualize\_traj} &
Given a frame and a target pose, draws the end-effector center's predicted path toward it on the
third-person and wrist images. \\
& \texttt{visualize\_gripper\_pose} &
Given a frame and a pose, draws the gripper's shape exactly projected onto the third-person image,
as a full view and a magnified crop. \\
\bottomrule
\end{tabular}
\vspace{-0.2cm}
\end{table}

\subsection{Reinforcement Learning with Agent-Proposed Actions}
\label{sec:rl}

\begin{algorithm}[t]
\caption{Reinforcement Learning Guided by Agent-Proposed Actions.}
\label{alg:main}
\small
\begin{algorithmic}[1]
\Require frozen base policy $\pi_{\mathrm{base}}$; reasoning agent $\textsc{AgentPropose}$
\State initialize critic $Q_\psi$, refinement policy $\pi_\theta$, replay buffer $\mathcal{B} \gets \emptyset$
\For{episode $e = 1, 2, \dots$}
  \State $\tau \gets \emptyset$
  \For{$t = 0, C, 2C, \dots$ until the episode ends}
    \State sample base reference chunk $\tilde a_{t:t+C-1} \sim \pi_{\mathrm{base}}(\cdot \mid s_t)$
    \State $a_{t:t+C-1} \sim \pi_\theta(\cdot \mid s_t, \tilde a_{t:t+C-1})$
    \State execute $a_{t:t+C-1}$, observe rewards $r_{t:t+C-1}$ and next state $s_{t+C}$
    \State append $\langle s_t,\, a_{t:t+C-1},\, \tilde a_{t:t+C-1},\, \hat a_{t:t+C-1} = \emptyset,\, r_{t:t+C-1},\, s_{t+C} \rangle$ to $\tau$
  \EndFor
  \State \textbf{if} $\tau$ failed \textbf{then} $\tau \gets \textsc{AgentPropose}(\tau)$ \Comment{agent diagnosis fills proposals $\hat a$ at chosen states}
  \State $\mathcal{B} \gets \mathcal{B} \cup \tau$
  \For{$g = 1, \dots, G \cdot \lvert \tau \rvert$}
    \State sample batch $b \sim \mathcal{B}$ of transitions $\langle s,\, a,\, \tilde a,\, \hat a,\, r_{1:C},\, s' \rangle$
    \State compute target $\hat Q \gets \sum_{j=1}^{C} \gamma^{\,j-1} r_{j} + \gamma^{C}\, \mathbb{E}_{a' \sim \pi_\theta(\cdot \mid s', \tilde a')}\big[Q_{\psi'}(s', a')\big]$
    \State train critic: $\mathcal{L}_Q(\psi) = \mathbb{E}_b\big[\big(\hat Q - Q_\psi(s, a)\big)^2\big]$
    \State train policy: one step on $\mathcal{L}_\pi(\theta)$, with $a_\theta \sim \pi_\theta(\cdot \mid s, \tilde a)$
    \Statex \hspace{\algorithmicindent}\hspace{\algorithmicindent}$\displaystyle
      \mathcal{L}_\pi(\theta) \;=\; \mathbb{E}_{b}\!\left[\, -\,\frac{Q_\psi(s, a_\theta)}{\bar Q_b} \;+\;
      \begin{cases}
        \beta_{\mathrm{prop}}\,\lVert a_\theta - \hat a \rVert_2^2 & \text{if } \hat a \neq \emptyset \\[2pt]
        \beta_{\mathrm{base}}\,\lVert a_\theta - \tilde a \rVert_2^2 & \text{otherwise}
      \end{cases} \right]$
  \EndFor
\EndFor
\end{algorithmic}
\end{algorithm}

Our goal is to improve a pretrained policy through online RL, guided by the agentic diagnosis of Section~\ref{sec:diagnosis}. The agent's corrective proposals enter the actor loss as auxiliary anchor targets, steering policy improvement toward fixes for observed failures. Algorithm~\ref{alg:main} summarizes the procedure.

\textbf{Problem formulation.}
We consider an MDP $(\mathcal{S}, \mathcal{A}, P, r, \gamma)$ with reward $r=-1$ at every time step and $r=0$ upon task success, at which point the episode terminates. We assume access to a frozen pretrained base policy $\pi_{\mathrm{base}}$ that outputs action chunks of length $C$. Our goal is to learn a refinement policy $\pi_\theta(\cdot \mid s, \tilde{a})$: given the current state $s$ and a reference chunk $\tilde{a} \sim \pi_{\mathrm{base}}(\cdot \mid s)$, it outputs the action chunk $a$ to execute.

\textbf{Base RL algorithm.}
Our underlying RL algorithm follows RL Token~\citep{xu2026rl}. Specifically, we keep $\pi_{\mathrm{base}}$ frozen and train a lightweight refinement policy $\pi_\theta$, parameterized as a Gaussian with a small fixed standard deviation. During online episode rollouts, the robot executes one action chunk of length $C$ at each decision step. In a warmup phase (omitted from Algorithm~\ref{alg:main} for brevity), reference chunks $\tilde{a}_{t:t+C-1}\sim\pi_{\mathrm{base}}(\cdot\mid s_t)$ are sampled and executed directly; after warmup, the robot instead executes $a_{t:t+C-1}\sim\pi_\theta(\cdot\mid s_t,\tilde{a}_{t:t+C-1})$. 

The critic $Q_\psi(s,a)$ operates at the chunk level: it regresses on the executed chunk $a$ with TD target $\hat Q=\sum_{j=1}^{C}\gamma^{j-1}r_j+\gamma^{C}\,\E_{a'\sim\pi_\theta(\cdot\mid s',\tilde a')}[Q_{\psi'}(s',a')]$, bootstrapping from $\pi_\theta$ at the next chunk boundary. To softly constrain exploration to the neighborhood of the base policy's reference actions, the actor update draws $a_\theta\sim\pi_\theta(\cdot\mid s,\tilde a)$ and minimizes $\mathcal L_\pi(\theta)=\E_b[-Q_\psi(s,a_\theta)/\bar Q_b+\beta_{\mathrm{base}}\,\lVert a_\theta-\tilde a\rVert_2^2]$, where $\tilde a$ is the reference chunk and $\bar Q_b$ is a detached batch normalizer for the Q term.

\textbf{Integrating agent proposals.}
When an episode fails, we invoke the diagnosis agent of Section~\ref{sec:diagnosis} on the recorded trajectory. It selects a subset of chunk-boundary states and proposes a corrective action chunk $\hat{a}$ at each. The diagnosis is conducted post-hoc over the completed trajectory, and the proposed chunks are not executed in the environment. We therefore dispatch diagnoses for multiple episodes in parallel; whenever one completes, its proposals are written into the replay buffer and take effect in subsequent policy updates. This design ensures that the agent's reasoning time does not block online data collection or training.

The proposals enter training through the actor loss, steering the policy toward the agent's corrections. To this end, we make its auxiliary behavior cloning term state-dependent, so that the actor minimizes
\begin{equation}
\mathcal L_\pi(\theta)=\E_b\!\left[-\frac{Q_\psi(s,a_\theta)}{\bar Q_b}+
\begin{cases}
\beta_{\mathrm{prop}}\,\lVert a_\theta-\hat a\rVert_2^2 & \text{if the agent proposed a correction at } s\\[2pt]
\beta_{\mathrm{base}}\,\lVert a_\theta-\tilde a\rVert_2^2 & \text{otherwise}
\end{cases}\right].
\label{eq:actor-loss}
\end{equation}
We set $\beta_{\mathrm{prop}}=0.1$ and $\beta_{\mathrm{base}}=0.01$, since the base reference serves only as a soft regularizer that keeps exploration local, whereas a proposal is a more trusted target that the policy is drawn toward more strongly. Meanwhile, the critic term remains active, so if a proposal turns out to lower returns, the value gradient drives the policy away from it.

%% file: texts/experiments.tex
\section{Experiments}

In this section, we aim to answer the following research questions:
i)~how much does agentic guidance improve the sample efficiency of online RL?
ii)~given the same agent proposals, what does RL add over directly imitating them?
iii)~how does our training-time guidance approach relate to zero-shot agentic control?
iv)~how does the diagnosis agent use its tools, and how much do they matter for downstream policy performance?
We first describe the experimental setup in Section~\ref{sec:setup}, then address i)--iii) in Section~\ref{sec:results} and iv) in Section~\ref{sec:diagnosis_analysis}.

\subsection{Experimental Setup}

\label{sec:setup}
\textbf{Tasks and environment.}
We evaluate on the LIBERO benchmark~\citep{liu2023libero}, a suite of simulated tabletop manipulation tasks. Following FRS~\citep{tang2026frs}, we use their ten hard LIBERO-90 tasks (see Figure~\ref{fig:main_result} for the full task list).
The online interaction budget is $400$ episodes per task. Each episode has a horizon of $400$ environment steps, and episodes that exceed this limit are counted as failures. At every step the policy observes two RGB camera views (exocentric scene and wrist) together with proprioceptive state, and outputs $7$-dimensional actions in chunks of length~$10$.

\textbf{Base policy.}
Our base policy is $\pi_{0.5}$~\citep{intelligence2025pi_}, a flow-matching vision-language-action model. Following FRS~\citep{tang2026frs}, we use OpenPI's off-the-shelf $\pi_{0.5}$-LIBERO checkpoint, which is trained on all LIBERO task suites except the LIBERO-90 tasks and is therefore out-of-distribution on our ten evaluation tasks. It achieves near-zero success on the ten tasks.

\textbf{Evaluation metrics.}
Our main metric is \emph{success throughput}: the number of successful evaluation episodes divided by the total steps across all evaluation episodes, capturing both success rate and completion speed in a single number. We normalize per task by a $\pi_{0.5}$ variant fine-tuned on LIBERO-90, so that $1.0$ corresponds to solving the task on every attempt as quickly as this in-distribution expert.

\subsection{Main Results}
\label{sec:results}

\begin{figure}[t]
    \centering
    \includegraphics[width=\textwidth]{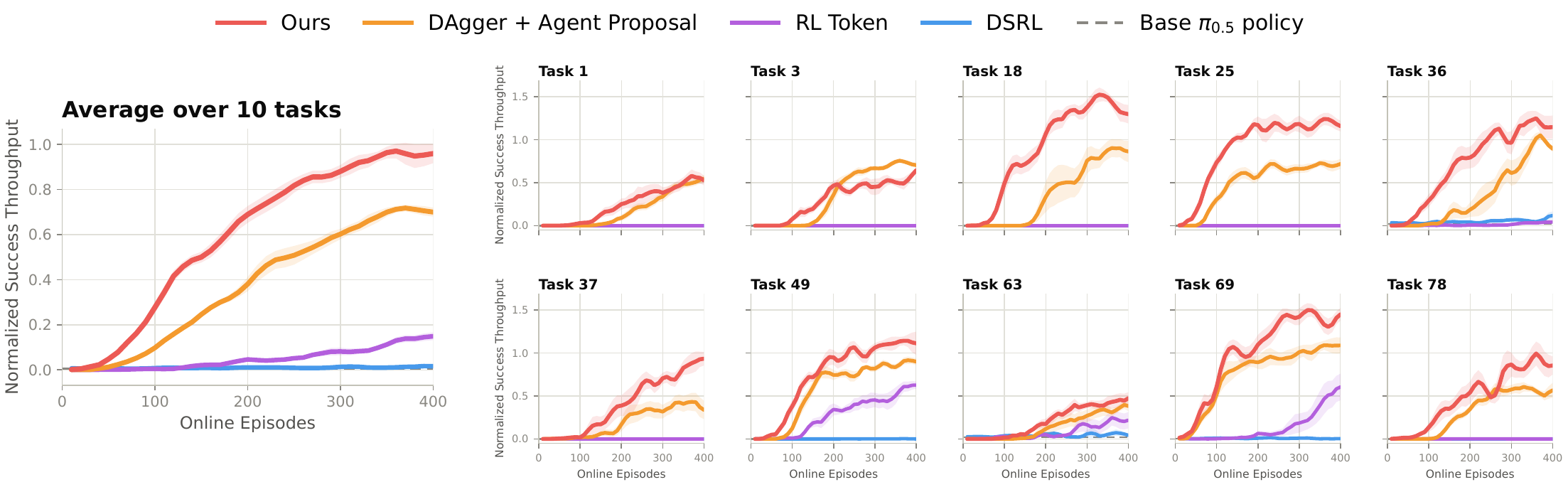}
    \vspace{-5mm}
    \caption{Main results on ten LIBERO tasks.
    We report normalized success throughput over the online interaction budget of 400 episodes, shown per task and averaged over all ten tasks (left).
    Curves show the mean over six seeds and shaded regions denote the standard error.}
    \label{fig:main_result}
\end{figure}

\paragraph{Comparison to online policy-improvement baselines.}
We compare against two families of training-based methods that build on the same frozen base policy.
\begin{itemize}[leftmargin=1.2em, itemsep=2pt, topsep=2pt]
\item RL that improves the base policy. \textbf{RL Token} is our full algorithm with the agent proposals removed. This recovers the RL algorithm of RLT~\citep{xu2026rl}, and drops its demonstration-trained RL-token readout, teleoperator interventions during rollouts, and critical-phase resets. \textbf{DSRL}~\citep{wagenmaker2025dsrl} instead steers the base policy through latent-space reinforcement learning.
\item Imitation ablation of our method that removes the RL objective from Eq.~\eqref{eq:actor-loss}. After a warmup phase that initializes the refinement network to the base policy, the actor imitates the agent's corrective proposals as its sole training signal, with no base-policy anchoring and no value-based improvement. This resembles DAgger~\citep{ross2011reduction} with the diagnosis agent in place of an expert; we refer to it as \textbf{DAgger + Agent Proposal}. This baseline and our method use the same agent model (Fable~5.1 with high reasoning effort) for fair comparison.
\end{itemize}

Figure~\ref{fig:main_result} summarizes our main results. Our method reaches an average normalized success throughput of $0.96$ within the $400$-episode budget. This is nearly $7\times$ that of the best pure-RL baseline (RL Token, $0.14$), showing the substantial impact of agentic guidance. It is also $35\%$ higher than DAgger + Agent Proposal ($0.71$), demonstrating the added value of RL over imitating the agent's proposals alone. On Tasks~18, 25, 36, 49, and 69 our normalized success throughput exceeds $1.0$ ($1.16$ to $1.39$), meaning the learned policy solves these tasks faster than the in-distribution fine-tuned $\pi_{0.5}$.

\begin{table}[t]
\centering
\caption{\textit{RL + Agent Proposal} versus \textit{DAgger + Agent Proposal}, compared separately under a stronger (Fable~5.1) and a weaker (Opus~4.8) agent model.
We report the mean success rate ($\uparrow$) and the mean length of successful episodes (in environment steps, $\downarrow$), averaged over all tasks and broken down per task.
Within each agent model, the better of RL and DAgger on each column is in bold.}
\label{tab:model_ablation}
\footnotesize
\setlength{\tabcolsep}{4pt}
\begin{tabular}{@{}c l c >{\scriptsize}c >{\scriptsize}c >{\scriptsize}c >{\scriptsize}c >{\scriptsize}c >{\scriptsize}c >{\scriptsize}c >{\scriptsize}c >{\scriptsize}c >{\scriptsize}c @{}}
\toprule
 & Method & Overall & T1 & T3 & T18 & T25 & T36 & T37 & T49 & T63 & T69 & T78 \\
\midrule
\multirow{4}{*}{\textbf{Success Rate}~$\uparrow$}
 & RL~{\scriptsize(Fable 5.1)}     & \textbf{0.88} & 0.74 & 0.87 & \textbf{0.95} & \textbf{0.95} & \textbf{0.93} & \textbf{0.95} & \textbf{0.97} & \textbf{0.64} & \textbf{0.99} & \textbf{0.80} \\
 & DAgger~{\scriptsize(Fable 5.1)} & 0.84 & \textbf{0.78} & \textbf{0.95} & 0.89 & 0.90 & \textbf{0.95} & 0.65 & \textbf{0.98} & 0.59 & \textbf{0.98} & 0.71 \\
\cmidrule(l){2-13}
 & RL~{\scriptsize(Opus 4.8)}      & \textbf{0.58} & \textbf{0.17} & \textbf{0.01} & \textbf{0.83} & \textbf{0.86} & \textbf{0.80} & \textbf{0.72} & \textbf{0.86} & \textbf{0.29} & \textbf{0.93} & \textbf{0.36} \\
 & DAgger~{\scriptsize(Opus 4.8)}  & 0.26 & 0.04 & \textbf{0.00} & 0.53 & 0.36 & 0.19 & 0.31 & 0.53 & 0.01 & 0.63 & 0.01 \\
\midrule
\multirow{4}{*}{\shortstack{\textbf{Successful Episode}\\\textbf{Length}~$\downarrow$}}
 & RL~{\scriptsize(Fable 5.1)}     & \textbf{146} & \textbf{249} & \textbf{223} & \textbf{119} & \textbf{105} & \textbf{127} & \textbf{126} & \textbf{114} & \textbf{229} & \textbf{74} & \textbf{98} \\
 & DAgger~{\scriptsize(Fable 5.1)} & 179 & 259 & \textbf{219} & 169 & 168 & 157 & 198 & 150 & 263 & 91 & 118 \\
\cmidrule(l){2-13}
 & RL~{\scriptsize(Opus 4.8)}      & \textbf{167} & 284 & 338 & \textbf{120} & \textbf{122} & \textbf{137} & \textbf{130} & \textbf{107} & \textbf{228} & \textbf{76} & 128 \\
 & DAgger~{\scriptsize(Opus 4.8)}  & 173 & \textbf{275} & \textbf{295} & 129 & 138 & 188 & 137 & 131 & 241 & 105 & \textbf{88} \\
\bottomrule
\end{tabular}
\vspace{-0.2cm}
\end{table}

\paragraph{RL versus DAgger under agents of different strength.}
We compare our method against the DAgger ablation while varying the agent model that supplies the corrections, using a stronger model (Fable~5.1) and a weaker one (Opus~4.8); results are reported in Table~\ref{tab:model_ablation}.
With the stronger agent, DAgger attains a success rate close to RL on average ($0.84$ vs.\ $0.88$) and even surpasses it on Tasks~1 and~3, consistent with the theoretical guarantee that interactive imitation recovers near-expert performance when the corrective labels are near-optimal~\citep{ross2011reduction, rajaraman2021value}. RL nonetheless completes successful episodes in $18\%$ fewer steps on average ($146$ vs.\ $179$), because optimizing discounted return encourages the policy to reach the goal quickly.
With the weaker agent, RL leads in success rate by a wide margin ($0.58$ vs.\ $0.26$). Online rollouts let the policy discover better actions through exploration, and the learned critic then drives it away from poor proposed actions. In contrast, DAgger is fundamentally limited by the quality of the proposals it imitates.

\begin{table}[t]
\centering
\vspace{-0.1cm}
\begin{minipage}[t]{0.493\textwidth}
\centering
\caption{Task performance of our method and CaP-Agent0. Our policy is evaluated at its final checkpoint after the $400$-episode online budget. CaP-Agent0 is zero-shot and requires no training.}
\label{tab:agent_direct_perf}
\small
\setlength{\tabcolsep}{4pt}
\begin{tabular}{@{}lcc@{}}
\toprule
 & CaP-Agent0 & Ours \\
\midrule
Success Rate {\scriptsize (within 400 steps)}~$\uparrow$  & 0.00 & 0.88 \\
Success Rate {\scriptsize (within 5000 steps)}~$\uparrow$ & 0.51 & --   \\
Successful Episode Length~$\downarrow$             & 2589 & 146  \\
\bottomrule
\end{tabular}
\end{minipage}\hfill
\begin{minipage}[t]{0.475\textwidth}
\centering
\caption{Foundation-model (Fable~5.1) usage of our method and CaP-Agent0. We report per-diagnosis cost during training for our method and per-trial cost at evaluation for CaP-Agent0.}
\label{tab:agent_direct_llm}
\small
\begin{tabular}{@{}ccc@{}}
\toprule
\multirow{2}{*}{\makecell{\textbf{CaP-Agent0}\\{\scriptsize(per trial in evaluation)}}} & Output Tokens & Wall Clock \\
 & 455K & 28 min \\
\midrule
\multirow{2}{*}{\makecell{\textbf{Ours}\\{\scriptsize(per diagnosis in training)}}} & \multicolumn{2}{c}{Output Tokens} \\
 & \multicolumn{2}{c}{36K} \\
\bottomrule
\end{tabular}
\end{minipage}
\end{table}

\begin{figure}[t]
  \centering
  \includegraphics[width=\textwidth]{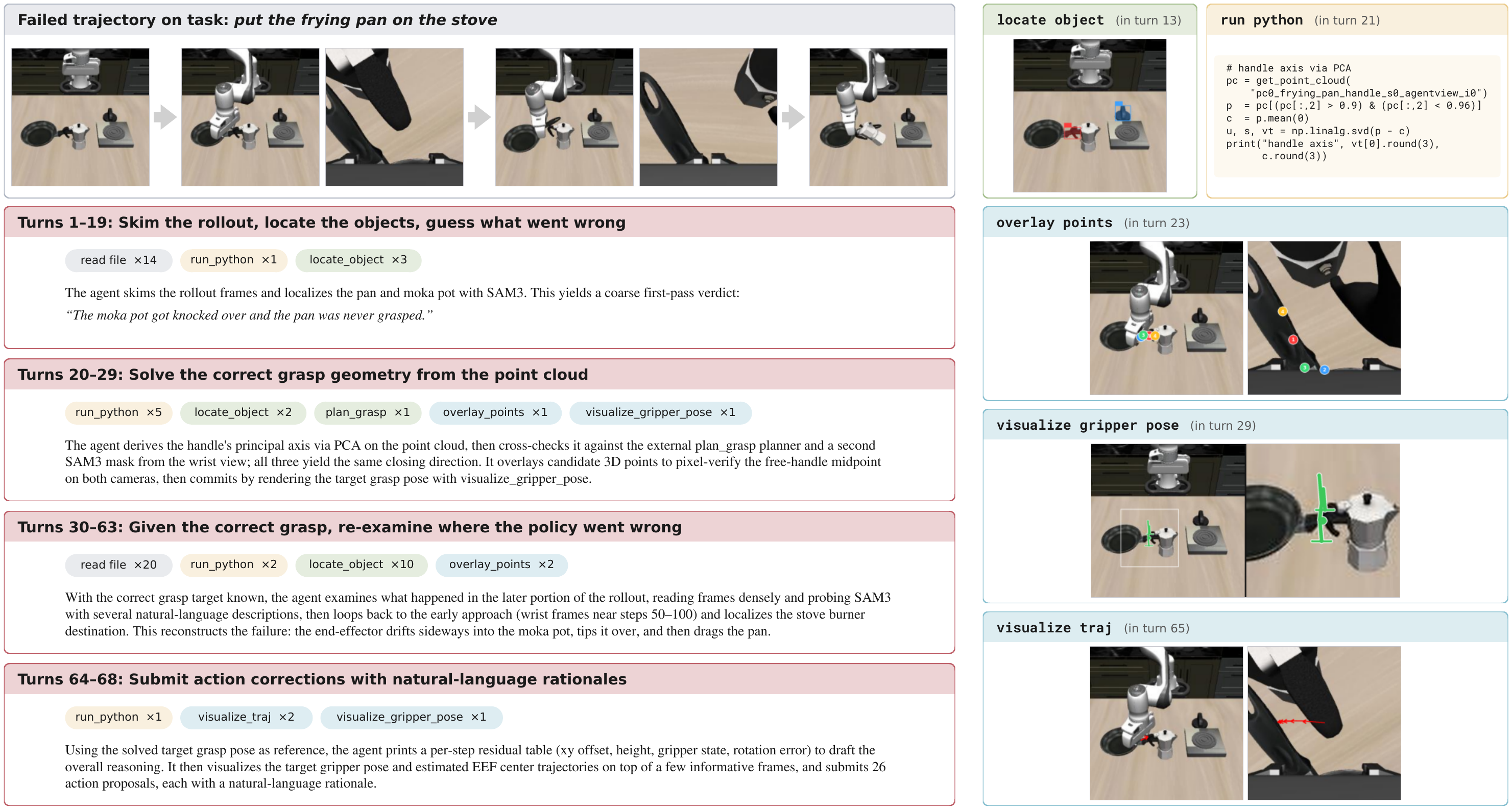}
  \vspace{-0.5cm}
  \caption{A representative diagnosis on a failed rollout of task~18, \emph{put the frying pan on the stove}. The gripper misses the pan handle, topples the moka pot, and times out (top left). We summarize the agent's diagnosis process and tool-use counts (bottom left), and show examples of tool use (right).}
  \label{fig:walkthrough}
  \vspace{-0.3cm}
\end{figure}

\paragraph{Comparison with CaP-Agent0.}
We include \textbf{CaP-Agent0}~\citep{fu2026cap}, an agent that controls the robot zero-shot through iterative code generation, as a reference for what direct agentic control can achieve on our tasks. It uses the same foundation model (Fable~5.1) and a perception-and-compute toolset at least as strong as that of our diagnosis agent. As shown in Table~\ref{tab:agent_direct_perf}, CaP-Agent0 solves roughly half the trials given a generous 5000-step horizon, confirming that foundation models carry a meaningful manipulation prior, though successful episodes average 2589 steps. The per-trial cost is also substantial (Table~\ref{tab:agent_direct_llm}): 455K output tokens and 28 minutes of wall-clock time. Because the foundation model reasons inside the control loop, this cost recurs on every trial; on a physical robot, execution is further slowed by the agent's reasoning latency.

As an alternative approach, our method confines all foundation-model usage to the training phase, where the agent analyzes collected trajectories offline at an average of 36K output tokens per diagnosis. Because multiple diagnoses run in parallel and asynchronously with trajectory rollouts, the agent's reasoning latency does not slow down training. After the 400-episode online budget the deployed policy is entirely agent-free, achieving 0.88 success rate within a 400-step horizon and averaging 146 steps per successful episode.

\subsection{Understanding the Diagnosis Agent}
\label{sec:diagnosis_analysis}

\paragraph{How the agent diagnoses a rollout.}
Figure~\ref{fig:walkthrough} illustrates a representative diagnosis. The agent segments the pan handle with \texttt{locate\_object} to obtain a 3D point cloud, computes its principal axis via PCA in \texttt{run\_python}, and cross-checks the grasp orientation against the external \texttt{plan\_grasp} planner. It then pixel-verifies the target point on both cameras with \texttt{overlay\_points} and renders the committed grasp pose with \texttt{visualize\_gripper\_pose}. With the correct pose established, the agent re-examines the full trajectory to pinpoint where the end-effector deviates from the target and submits corrective action proposals at 26 states.

\begin{table}[t]
\centering
\caption{Effect of removing tool groups on final policy performance. We report normalized success throughput (mean\,$\pm$\,standard error over six seeds).}
\label{tab:tool_ablation_perf}
\small
\setlength{\tabcolsep}{4pt}
\begin{tabular}{@{}ccccc@{}}
\toprule
All tools & w/o numeric computation & w/o external models & w/o visualization & w/o any tools \\
\midrule
$\mathbf{0.96}${\scriptsize$\,\pm\,0.05$} & $0.93${\scriptsize$\,\pm\,0.03$} & $0.88${\scriptsize$\,\pm\,0.03$} & $0.92${\scriptsize$\,\pm\,0.03$} & $0.75${\scriptsize$\,\pm\,0.02$} \\
\bottomrule
\end{tabular}
\end{table}

\begin{figure}[t]
    \centering
    \includegraphics[width=\textwidth]{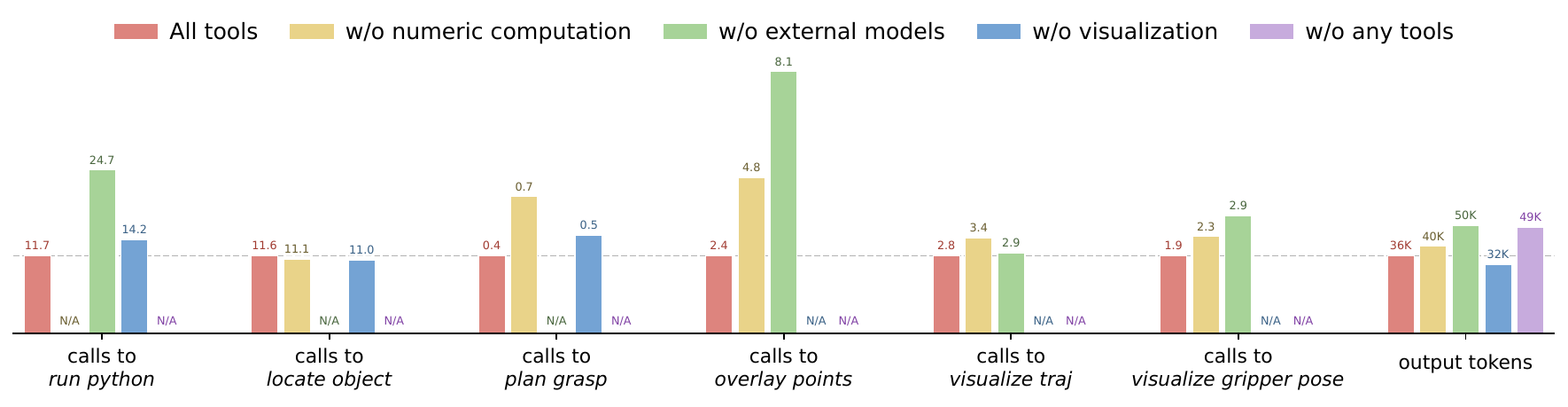}
    \vspace{-6mm}
    \caption{Average tool-call counts and output tokens per diagnosis for the full agent and each ablation variant. Each metric is normalized to the \emph{All tools} agent, whose value is marked by the grey dashed line. Bars are annotated with absolute values.}
    \label{fig:tool_ablation}
\end{figure}

\paragraph{Ablation of the agent's tools.}
We ablate each of the three tool groups in Table~\ref{tab:tools} from the diagnosis agent while keeping everything else identical. As shown in Table~\ref{tab:tool_ablation_perf}, removing any single group leads to a mild throughput drop (at most $0.08$, for external models), suggesting that the agent is relatively robust to partial tool removal. Figure~\ref{fig:tool_ablation} shows why: when a tool group is unavailable, the agent compensates by increasing its use of the remaining tools. For example, removing the external perception models roughly doubles the agent's \texttt{run\_python} calls ($11.7 \to 24.7$) and more than triples its \texttt{overlay\_points} calls ($2.4 \to 8.1$), as it writes custom code to localize objects and overlays the results for visual verification. This substitution avoids a large performance drop, though output tokens per diagnosis rise by about $40\%$ due to the additional reasoning effort. However, removing every capability tool at once leaves the agent with only read-only file access and forces it to reason in text alone. Throughput drops sharply to $0.75$, far below any single-group removal, confirming that the tools collectively provide grounding that text-only reasoning cannot fully recover.

%% file: texts/conclusion.tex
\section{Conclusion}

Sample efficiency remains a key bottleneck for reinforcement learning over pretrained robot policies, because the algorithm cannot reason about why a rollout failed or how to correct it.
Foundation models carry exactly this understanding and can translate it into action-level decisions.
We introduce a framework that channels this prior into RL by having a tool-using reasoning agent analyze failed trajectories asynchronously and propose corrective actions, which enter policy updates through a soft imitation loss.
On ten LIBERO tasks, this guidance yields roughly $7\times$ the normalized success throughput of the strongest pure-RL baseline.
RL over imperfect agent proposals also substantially outperforms directly imitating them, and the gap widens as the guiding model becomes weaker.
Future work will transfer the full pipeline to real-world reinforcement learning on physical robots.

%% file: texts/appendix.tex
\clearpage
\appendix

\section{Implementation Details}
\label{app:implementation}

\subsection{Pose-to-Action-Chunk Conversion}
\label{app:pose_to_action}

At each state it chooses to correct, the diagnosis agent (Section~\ref{sec:diagnosis}) outputs a short-term target end-effector pose $(p_g, R_g)$ and a gripper command $\gamma_g \in \{-1, +1\}$. The policy's action space is a 7-D OSC-delta command whose first six dimensions lie in $[-1,1]$: at each control step, the LIBERO environment scales the action's translational and rotational blocks by per-axis limits $L_\text{pos}$ and $L_\text{rot}$ respectively, treats the scaled rotational block as an axis-angle delta, and applies both to the current end-effector pose to form a commanded target. We convert $(p_g, R_g, \gamma_g)$ into a length-$C$ chunk of such actions.

We empirically measure that, in the collision-free regime, an action $a$ moves the end-effector by approximately $a \cdot S_\text{pos}$ meters and $a \cdot S_\text{rot}$ radians per step. Using this linear model as a forward predictor, we iteratively compute the remaining pose error in commanded-step units (dividing by $L$), clip the translational and rotational blocks independently to $[-1,1]$, and advance an open-loop pose estimate by $S$; see Algorithm~\ref{alg:pose_to_chunk}. The gripper command is concatenated onto each row to produce $\hat a \in \mathbb{R}^{C \times 7}$.

This open-loop heuristic does not model contact forces or long-horizon tracking error, so it is reliable only for short chunks and unobstructed paths; the agent's prompt makes both limitations explicit. The same forward model powers the \texttt{visualize\_traj} tool that the agent uses to preview the end-effector's predicted path during reasoning, so the trajectory the agent visually verifies is the trajectory implied by the emitted chunk.

\begin{algorithm}
\caption{Pose-to-action-chunk conversion.}
\label{alg:pose_to_chunk}
\small
\begin{algorithmic}[1]
\Function{PoseToChunk}{$p_g,\, R_g,\; p_0,\, R_0,\; C$}
  \Statex \hspace{1.5em} \textbf{Input:} target pose $(p_g,\, R_g)$; starting end-effector pose $(p_0,\, R_0)$; chunk length $C$
  \Statex \hspace{1.5em} \textbf{Output:} 6-D action delta sequence $\Delta \in \mathbb{R}^{C \times 6}$
  \For{$i = 0,\, 1,\, \dots,\, C-1$}
    \State $\delta_\text{pos} \gets (p_g - p_i) \,/\, L_\text{pos}$
      \Comment{remaining error in units of one commanded step}
    \State $\delta_\text{rot} \gets \mathrm{AxisAngle}(R_g\, R_i^\top) \,/\, L_\text{rot}$
    \State $a_\text{pos} \gets \delta_\text{pos} \,/\, \max\!\big(1,\; \max_{j} |\delta_{\text{pos},j}|\big)$
      \Comment{independently clip each block to $[-1, 1]$}
    \State $a_\text{rot} \gets \delta_\text{rot} \,/\, \max\!\big(1,\; \max_{j} |\delta_{\text{rot},j}|\big)$
    \State $\Delta_i \gets [\, a_\text{pos},\; a_\text{rot} \,]$
    \State $p_{i+1} \gets p_i + a_\text{pos} \cdot S_\text{pos}$
      \Comment{advance open-loop pose estimate with empirical scales}
    \State $R_{i+1} \gets \mathrm{AxisAngleToMat}(a_\text{rot} \cdot S_\text{rot}) \cdot R_i$
  \EndFor
  \State \Return $\Delta$
\EndFunction
\end{algorithmic}
\end{algorithm}

\subsection{RL Algorithm Details}
\label{app:rl_details}
\textbf{State featurization and networks.}
Each camera image is encoded by a frozen DINOv2-small~\citep{oquab2023dinov2} into a $384$-D embedding and concatenated with $8$-D proprioception (end-effector position, axis-angle orientation, and gripper qpos) to form the RL state. The actor $\pi_\theta(\cdot\mid s, \tilde a)$ is a two-layer MLP ($[512, 512]$, ReLU, $\tanh$ output) modeling a Gaussian with fixed $\sigma = 0.1$. The critic $Q_\psi(s, a)$ is a three-layer MLP ($[768, 512, 256]$, ReLU, LayerNorm) with a REDQ ensemble~\citep{chen2021randomized} of $N{=}10$ heads; the TD target takes the minimum over $2$ randomly sampled members.

\textbf{Reference-action dropout.}
Following RLT~\citep{xu2026rl}, we zero the reference chunk for $50\%$ of training transitions so the actor sees $(s, \mathbf{0})$ instead of $(s, \tilde a)$. We empirically found it helpful to exclude proposal rows from this mask.

\textbf{Balanced sampling of proposal transitions.}
We sample each training batch with a fixed $50\%/50\%$ ratio of proposal to non-proposal transitions, to ensure that proposal states are sufficiently trained on.

\begin{table}[h]
\centering
\caption{RL hyperparameters.}
\label{tab:rl_hparams}
\footnotesize
\setlength{\tabcolsep}{6pt}
\begin{tabular}{@{}ll@{}}
\toprule
\textbf{Description} & \textbf{Value} \\
\midrule
Chunk length $C$ & $10$ \\
Discount $\gamma$, per low-level step & $0.999$ \\
Target-network Polyak coefficient $\tau$ & $0.005$ \\
\midrule
Actor Adam learning rate & $10^{-4}$ \\
Critic Adam learning rate & $3\times 10^{-4}$ \\
Actor Adam $(\beta_1, \beta_2)$ / weight decay & $(0.9,\, 0.999)$ / $10^{-6}$ \\
Critic Adam $(\beta_1, \beta_2)$ / weight decay & $(0.95,\, 0.999)$ / $10^{-6}$ \\
Batch size & $128$ \\
Actor gradient updates per env step & $1$ \\
Critic gradient updates per env step & $10$ \\
\midrule
Replay buffer capacity (chunk transitions) & $10^{5}$ \\
Warmup episodes (execute $\tilde a$ verbatim) & $20$ \\
Learning-starts threshold (transitions) & $500$ \\
\bottomrule
\end{tabular}
\end{table}

\section{Additional Experiment Results}
\label{app:additional_results}

\paragraph{Ablation on the number of proposals per diagnosis.}
\label{app:k_sweep}
Our default implementation places no explicit cap on the number of corrective proposals the diagnosis agent submits per failed episode, so the agent is free to submit a proposal at up to every chunk boundary in the trajectory. With chunk length $C{=}10$ and a $400$-step episode horizon, this ceiling is $K{=}40$. We ablate this design by additionally training our method with caps $K\in\{1, 5, 10, 15, 20, 30\}$: the prompt instructs the agent that it may propose corrections at at most $K$ of the candidate chunk boundaries. Table~\ref{tab:k_sweep} summarizes the results.

Reducing $K$ to $5$ or $1$ cuts output tokens from $36$K to $22$K and $14$K, but throughput drops proportionally ($0.88$ and $0.70$). Beyond $K{\approx}10$, throughput largely plateaus and even dips slightly at the uncapped default, while token cost continues to grow with $K$. We conjecture that proposals beyond the first ${\sim}10$ contribute little because the agent's additional corrections become less accurate, or because the remaining failure states are inherently difficult to correct. We default to no cap for simplicity of the algorithm.

\begin{table}[h]
\centering
\caption{Effect of the per-diagnosis proposal cap $K$, averaged over $10$ tasks at the end of the $400$-episode budget. $K{=}40$ is the uncapped default used in the main results.}
\label{tab:k_sweep}
\small
\resizebox{\textwidth}{!}{%
\begin{tabular}{@{}lccccccc@{}}
\toprule
 & $K{=}1$ & $K{=}5$ & $K{=}10$ & $K{=}15$ & $K{=}20$ & $K{=}30$ & $K{=}40$ (default) \\
\midrule
Normalized Success Throughput & $0.70 \pm 0.02$ & $0.88 \pm 0.02$ & $1.02 \pm 0.02$ & $0.99 \pm 0.03$ & $1.00 \pm 0.02$ & $1.01 \pm 0.04$ & $0.96 \pm 0.05$ \\
Output Tokens / Diagnosis & 14K & 22K & 28K & 31K & 33K & 35K & 36K \\
Proposals / Diagnosis & 0.96 & 4.88 & 9.50 & 14.03 & 18.36 & 26.69 & 28.33 \\
\bottomrule
\end{tabular}%
}
\end{table}

\paragraph{Ablation on the diagnoser model.}
\label{app:model_sweep}
We additionally evaluate our framework with three alternative diagnoser models: Claude Opus~4.8, GPT-6 Astra, and GPT-5.6 Sol, keeping all tools, prompts, and RL hyperparameters fixed. As shown in Table~\ref{tab:model_sweep}, Fable~5.1 achieves the highest throughput among the four models under the current framework, while the two GPT models are substantially more token-efficient, using roughly a third of the output tokens per diagnosis compared to Fable and Opus~4.8.

\begin{table}[h]
\centering
\caption{Effect of the diagnoser model at the end of the $400$-episode budget, averaged over $10$ tasks and $6$ seeds. Fable~5.1 is the default used in the main results.}
\label{tab:model_sweep}
\small
\begin{tabular}{@{}lcccc@{}}
\toprule
 & Fable 5.1 (default) & Opus 4.8 & GPT-6 Astra & GPT-5.6 Sol \\
\midrule
Normalized Success Throughput & $0.96 \pm 0.05$ & $0.56 \pm 0.02$ & $0.59 \pm 0.06$ & $0.63 \pm 0.05$ \\
Output Tokens / Diagnosis & 36K & 36K & 13K & 12K \\
Proposals / Diagnosis & 28.33 & 4.33 & 26.51 & 4.96 \\
\bottomrule
\end{tabular}
\end{table}

%% file: ref.bib
@article{galanti2026addressing,
  title={Addressing the Orchestration Gap in Generalist Robots via Physical Agency},
  author={Galanti, Liane and Shah, Dhruv and Dao, Tri},
  journal={arXiv preprint arXiv:2607.21725},
  year={2026}
}

@article{fu2026cap,
  title={CaP-X: A framework for benchmarking and improving coding agents for robot manipulation},
  author={Fu, Letian and Yu, Justin and El-Refai, Karim and Kou, Ethan and Xue, Haoru and Huang, Huang and Xiao, Wenli and Wang, Guanzhi and Niu, Dantong and Li, Fei-Fei and others},
  journal={arXiv preprint arXiv:2603.22435},
  year={2026}
}

@inproceedings{shi2025maestro,
  title={Maestro: Orchestrating robotics modules with vision-language models for zero-shot generalist robots},
  author={Shi, Junyao and Yang, Rujia and Chao, Kaitian and Wan, Bingqing Selina and Shao, Yifei Simon and Lei, Jiahui and Qian, Jianing and Le, Long and Chaudhari, Pratik and Daniilidis, Kostas and others},
  booktitle={NeurIPS 2025 Workshop on Space in Vision, Language, and Embodied AI},
  year={2025}
}

@article{xiao2026enpire,
  title={ENPIRE: Agentic Robot Policy Self-Improvement in the Real World},
  author={Xiao, Wenli and Xie, Jia and Zhang, Tonghe and Lin, Haotian and Fu, Letian and Xue, Haoru and Lu, Jalen and Yang, Yi and Dai, Cunxi and Wang, Zi and others},
  journal={arXiv preprint arXiv:2606.19980},
  year={2026}
}

@article{lu2026aspire,
  title={ASPIRE: Agentic/Skills Discovery for Robotics},
  author={Lu, Runyu and Wu, Yubo and Kou, Ethan and Fu, Letian and Xiao, Wenli and Mandlekar, Ajay and Xu, Yinzhen and Shi, Guanya and Goldberg, Ken and Chen, Ang and others},
  journal={arXiv preprint arXiv:2607.00272},
  year={2026}
}

@article{chen2026gap,
  title={GaP: A Graph-as-Policy Multi-Agent Self-Learning Harness For Variational Automation Tasks},
  author={Chen, Kaiyuan and Xie, Shuangyu and Fu, Letian and Yu, Justin and Pacini, William and Bajamahal, Sandeep and Kim, Hudson and Drake, Jaimyn and Kim, Daehwa and Xue, Haoru and others},
  journal={arXiv preprint arXiv:2607.05369},
  year={2026}
}

@misc{su2026astra,
  title        = {{GPT 6 Astra} as an Embodied Policy},
  author       = {Su, Jiayi and Zheng, Yixin and Yan, Mi and Yi, Li and Zhang, Zhizheng and Wang, He},
  year         = {2026},
  howpublished = {Technical report and code},
  url          = {https://github.com/anonymous-report-421/eval-of-gpt-6-astra-as-policy}
}

@article{chen2026accelerating,
  title={Accelerating Robotic Reinforcement Learning with Agent Guidance},
  author={Chen, Haojun and Zou, Zili and Ma, Chengdong and Pu, Yaoxiang and Zhang, Haotong and Chen, Yuanpei and Yang, Yaodong},
  journal={arXiv preprint arXiv:2602.11978},
  year={2026}
}

@article{hu2026via,
  title={VIA: Visual Interface Agent for Robot Control},
  author={Hu, Hengyuan and Sundaresan, Priya and Gao, Jensen and Sadigh, Dorsa},
  journal={arXiv preprint arXiv:2607.11119},
  year={2026}
}

@article{deng2026uniintervene,
  title={UniIntervene: Agentic Intervention for Efficient Real-World Reinforcement Learning},
  author={Deng, Haoyuan and Gao, Yitong and Lin, Yudong and Liu, Haichao and Wu, Zhenyu and Wang, Ziwei},
  journal={arXiv preprint arXiv:2606.12372},
  year={2026}
}

@misc{pi06vla,
      title={{$\pi^{*}_{0.6}$}: a {VLA} {That} {Learns} {From} {Experience}}, 
      author={Physical Intelligence},
      year={2025},
      eprint={2511.14759},
      archivePrefix={arXiv},
      primaryClass={cs.LG},
      url={https://arxiv.org/abs/2511.14759}, 
}

@article{li2025gr,
  title={Gr-rl: Going dexterous and precise for long-horizon robotic manipulation},
  author={Li, Yunfei and Ma, Xiao and Xu, Jiafeng and Cui, Yu and Cui, Zhongren and Han, Zhigang and Huang, Liqun and Kong, Tao and Liu, Yuxiao and Niu, Hao and others},
  journal={arXiv preprint arXiv:2512.01801},
  year={2025}
}

@article{xu2026rl,
  title={RL Token: Bootstrapping Online RL with Vision-Language-Action Models},
  author={Xu, Charles and Springenberg, Jost Tobias and Equi, Michael and Amin, Ali and Esmail, Adnan and Levine, Sergey and Ke, Liyiming},
  journal={arXiv preprint arXiv:2604.23073},
  year={2026}
}

@article{luo2025precise,
  title={Precise and dexterous robotic manipulation via human-in-the-loop reinforcement learning},
  author={Luo, Jianlan and Xu, Charles and Wu, Jeffrey and Levine, Sergey},
  journal={Science Robotics},
  volume={10},
  number={105},
  pages={eads5033},
  year={2025},
  publisher={American Association for the Advancement of Science}
}

@article{lei2025rl,
  title={Rl-100: Performant robotic manipulation with real-world reinforcement learning},
  author={Lei, Kun and Li, Huanyu and Yu, Dongjie and Wei, Zhenyu and Guo, Lingxiao and Jiang, Zhennan and Wang, Ziyu and Liang, Shiyu and Xu, Huazhe},
  journal={arXiv preprint arXiv:2510.14830},
  year={2025}
}

@inproceedings{guo2025improving,
  title={Improving vision-language-action model with online reinforcement learning},
  author={Guo, Yanjiang and Zhang, Jianke and Chen, Xiaoyu and Ji, Xiang and Wang, Yen-Jen and Hu, Yucheng and Chen, Jianyu},
  booktitle={2025 IEEE International Conference on Robotics and Automation (ICRA)},
  pages={15665--15672},
  year={2025},
  organization={IEEE}
}

@inproceedings{psenka2024qsm,
  title     = {Learning a Diffusion Model Policy from Rewards via {Q}-Score Matching},
  author    = {Michael Psenka and Alejandro Escontrela and Pieter Abbeel and Yi Ma},
  booktitle = {International Conference on Machine Learning (ICML)},
  year      = {2024},
  eprint        = {2312.11752},
  archivePrefix = {arXiv},
  primaryClass  = {cs.LG},
}

@article{ren2024dppo,
  title   = {Diffusion Policy Policy Optimization},
  author  = {Allen Z. Ren and Justin Lidard and Lars L. Ankile and Anthony Simeonov and Pulkit Agrawal and Anirudha Majumdar and Benjamin Burchfiel and Hongkai Dai and Max Simchowitz},
  journal = {arXiv preprint arXiv:2409.00588},
  year    = {2024},
  eprint        = {2409.00588},
  archivePrefix = {arXiv},
  primaryClass  = {cs.RO},
}

@inproceedings{park2025fql,
  title     = {Flow {Q}-Learning},
  author    = {Seohong Park and Qiyang Li and Sergey Levine},
  booktitle = {International Conference on Machine Learning (ICML)},
  year      = {2025},
  eprint        = {2502.02538},
  archivePrefix = {arXiv},
  primaryClass  = {cs.LG},
}

@inproceedings{zhang2025reinflow,
  title     = {{ReinFlow}: Fine-Tuning Flow Matching Policy with Online Reinforcement Learning},
  author    = {Tonghe Zhang and Chao Yu and Sichang Su and Yu Wang},
  booktitle = {Advances in Neural Information Processing Systems (NeurIPS)},
  year      = {2025},
  eprint        = {2505.22094},
  archivePrefix = {arXiv},
  primaryClass  = {cs.LG},
}

@article{mcallister2025fmpg,
  title   = {Flow Matching Policy Gradients},
  author  = {David McAllister and Songwei Ge and Brent Yi and Chung Min Kim and Ethan Weber and Hongsuk Choi and Haiwen Feng and Angjoo Kanazawa},
  journal = {International Conference on Learning Representation (ICLR)},
  year    = {2026},
  eprint        = {2507.21053},
  archivePrefix = {arXiv},
  primaryClass  = {cs.LG},
}

@article{xiao2025pld,
  title   = {Self-Improving Vision-Language-Action Models with Data Generation via Residual {RL}},
  author  = {Wenli Xiao and Haotian Lin and Andy Peng and Haoru Xue and Tairan He and Yuqi Xie and Fengyuan Hu and Jimmy Wu and Zhengyi Luo and Linxi "Jim" Fan and Guanya Shi and Yuke Zhu},
  journal = {arXiv preprint arXiv:2511.00091},
  year    = {2025},
  eprint        = {2511.00091},
  archivePrefix = {arXiv},
  primaryClass  = {cs.CV},
}

@inproceedings{nakamoto2024vgps,
  title     = {Steering Your Generalists: Improving Robotic Foundation Models via Value Guidance},
  author    = {Mitsuhiko Nakamoto and Oier Mees and Aviral Kumar and Sergey Levine},
  booktitle = {Conference on Robot Learning (CoRL)},
  year      = {2024},
  eprint        = {2410.13816},
  archivePrefix = {arXiv},
  primaryClass  = {cs.RO},
}

@inproceedings{simsir2026lpds,
  title     = {Lagrangian Perturbation Diffusion Steering: Latent Reinforcement Learning for Generative Policies},
  author    = {Hikmet Simsir and Ozgur S. Oguz},
  booktitle = {arXiv preprint arXiv:2606.01151},
  year      = {2026},
  eprint        = {2606.01151},
  archivePrefix = {arXiv},
  primaryClass  = {cs.RO},
}

@article{tang2026frs,
  title   = {Improving Robotic Generalist Policies via Flow Reversal Steering},
  author  = {Andy Tang and William Chen and Andrew Wagenmaker and Chelsea Finn and Sergey Levine},
  journal = {arXiv preprint arXiv:2606.13675},
  year    = {2026},
  eprint        = {2606.13675},
  archivePrefix = {arXiv},
  primaryClass  = {cs.RO},
}

@article{lu2026unisteer,
  title   = {{UniSteer}: Unified Noise Steering for Efficient Human-Guided {VLA} Adaptation},
  author  = {Junjie Lu and Xinyao Qin and Yuhua Jiang and Kaixin Wang and Chuheng Zhang and Bin Liang and Jun Yang and Min Xu and Li Zhao},
  journal = {arXiv preprint arXiv:2605.10821},
  year    = {2026},
  eprint        = {2605.10821},
  archivePrefix = {arXiv},
  primaryClass  = {cs.RO},
}

@article{wagenmaker2025dsrl,
  title   = {Steering Your Diffusion Policy with Latent Space Reinforcement Learning},
  author  = {Andrew Wagenmaker and Mitsuhiko Nakamoto and Yunchu Zhang and Seohong Park and Waleed Yagoub and Anusha Nagabandi and Abhishek Gupta and Sergey Levine},
  journal = {arXiv preprint arXiv:2506.15799},
  year    = {2025},
  eprint        = {2506.15799},
  archivePrefix = {arXiv},
  primaryClass  = {cs.LG},
}

@inproceedings{carion2026sam,
  title={Sam 3: Segment anything with concepts},
  author={Carion, Nicolas and Gustafson, Laura and Hu, Yuan-Ting and Debnath, Shoubhik and Hu, Ronghang and Suris Coll-Vinent, Didac and Ryali, Chaitanya and Alwala, Kalyan Vasudev and Khedr, Haitham and Huang, Andrew and others},
  booktitle={International conference on learning representations},
  volume={2026},
  pages={138846--138923},
  year={2026}
}

@inproceedings{sundermeyer2021contact,
  title={Contact-graspnet: Efficient 6-dof grasp generation in cluttered scenes},
  author={Sundermeyer, Martin and Mousavian, Arsalan and Triebel, Rudolph and Fox, Dieter},
  booktitle={2021 IEEE international conference on robotics and automation (ICRA)},
  pages={13438--13444},
  year={2021},
  organization={IEEE}
}

@article{liu2023libero,
  title={Libero: Benchmarking knowledge transfer for lifelong robot learning},
  author={Liu, Bo and Zhu, Yifeng and Gao, Chongkai and Feng, Yihao and Liu, Qiang and Zhu, Yuke and Stone, Peter},
  journal={Advances in Neural Information Processing Systems},
  volume={36},
  pages={44776--44791},
  year={2023}
}

@inproceedings{ross2011reduction,
  title={A reduction of imitation learning and structured prediction to no-regret online learning},
  author={Ross, St{\'e}phane and Gordon, Geoffrey and Bagnell, Drew},
  booktitle={Proceedings of the fourteenth international conference on artificial intelligence and statistics},
  pages={627--635},
  year={2011},
  organization={JMLR Workshop and Conference Proceedings}
}

@article{rajaraman2021value,
  title={On the value of interaction and function approximation in imitation learning},
  author={Rajaraman, Nived and Han, Yanjun and Yang, Lin and Liu, Jingbo and Jiao, Jiantao and Ramchandran, Kannan},
  journal={Advances in Neural Information Processing Systems},
  volume={34},
  pages={1325--1336},
  year={2021}
}

@article{intelligence2025pi_,
    title={{$\pi_{0.5}$}: A Vision-Language-Action Model with Open-World Generalization},

  author={Intelligence, Physical and Black, Kevin and Brown, Noah and Darpinian, James and Dhabalia, Karan and Driess, Danny and Esmail, Adnan and Equi, Michael and Finn, Chelsea and Fusai, Niccolo and others},
  journal={arXiv preprint arXiv:2504.16054},
  year={2025}
}

@article{ye2026world,
  title={World action models are zero-shot policies},
  author={Ye, Seonghyeon and Ge, Yunhao and Zheng, Kaiyuan and Gao, Shenyuan and Yu, Sihyun and Kurian, George and Indupuru, Suneel and Tan, You Liang and Zhu, Chuning and Xiang, Jiannan and others},
  journal={arXiv preprint arXiv:2602.15922},
  year={2026}
}

@article{team2025gemini,
  title={Gemini robotics 1.5: Pushing the frontier of generalist robots with advanced embodied reasoning, thinking, and motion transfer},
  author={Team, Gemini Robotics and Abdolmaleki, Abbas and Abeyruwan, Saminda and Ainslie, Joshua and Alayrac, Jean-Baptiste and Arenas, Montserrat Gonzalez and Balakrishna, Ashwin and Batchelor, Nathan and Bewley, Alex and Bingham, Jeff and others},
  journal={arXiv preprint arXiv:2510.03342},
  year={2025}
}

@article{intelligence2026pi,
    title={{$\pi_{0.7}$}: A Steerable Generalist Robotic Foundation Model with Emergent Capabilities},
  author={Intelligence, Physical and Ai, Bo and Amin, Ali and Aniceto, Raichelle and Balakrishna, Ashwin and Balke, Greg and Black, Kevin and Bokinsky, George and Cao, Shihao and Charbonnier, Thomas and others},
  journal={arXiv preprint arXiv:2604.15483},
  year={2026}
}

@article{bjorck2025gr00t,
  title={Gr00t n1: An open foundation model for generalist humanoid robots},
  author={Bjorck, Johan and Casta{\~n}eda, Fernando and Cherniadev, Nikita and Da, Xingye and Ding, Runyu and Fan, Linxi and Fang, Yu and Fox, Dieter and Hu, Fengyuan and Huang, Spencer and others},
  journal={arXiv preprint arXiv:2503.14734},
  year={2025}
}

@article{oquab2023dinov2,
  title={Dinov2: Learning robust visual features without supervision},
  author={Oquab, Maxime and Darcet, Timoth{\'e}e and Moutakanni, Th{\'e}o and Vo, Huy and Szafraniec, Marc and Khalidov, Vasil and Fernandez, Pierre and Haziza, Daniel and Massa, Francisco and El-Nouby, Alaaeldin and others},
  journal={arXiv preprint arXiv:2304.07193},
  year={2023}
}

@article{chen2021randomized,
  title={Randomized ensembled double q-learning: Learning fast without a model},
  author={Chen, Xinyue and Wang, Che and Zhou, Zijian and Ross, Keith},
  journal={arXiv preprint arXiv:2101.05982},
  year={2021}
}
